\documentclass[sigconf,balance=false]{acmart}

\AtBeginDocument{%
  }

\usepackage{algorithm}
\usepackage{algorithmic}
\usepackage{multirow}
\copyrightyear{2027}
\acmYear{2027}
\setcopyright{cc}
\setcctype{by}
\acmConference[KDD '27]{Proceedings of the 33rd ACM SIGKDD Conference on Knowledge Discovery and Data Mining V.1}{August 01--05, 2027}{San Jose, CA, USA}
\acmBooktitle{Proceedings of the 33rd ACM SIGKDD Conference on Knowledge Discovery and Data Mining V.1 (KDD '27), August 01--05, 2027, San Jose, CA, USA}
\acmDOI{10.1145/3862868.3871475}
\acmISBN{979-8-4007-3134-1/2027/08}

\begin{document}

\title[DispatchEvolve: Autonomous Policy Evolution for Ride-Hailing Dispatch]{DispatchEvolve: Autonomous Policy Evolution for Industrial Ride-Hailing Dispatch Engines with Multi-Objective Constraints}

\author{Zirui Yuan}
\authornote{Equal contribution. Work done during internship at Didichuxing Co., Ltd.}
\affiliation{%
  \institution{The Hong Kong University of Science and Technology (Guangzhou)}
  \city{Guangzhou}
  \country{China}}
\email{zyuan779@connect.hkust-gz.edu.cn}

\author{Tengfei Lyu}
\authornotemark[1]
\affiliation{%
  \institution{The Hong Kong University of Science and Technology (Guangzhou)}
  \city{Guangzhou}
  \country{China}}
\email{tlyu077@connect.hkust-gz.edu.cn}

\author{Kai Wan}
\affiliation{%
  \institution{Didichuxing Co., Ltd.}
  \city{Beijing}
  \country{China}}
\email{peterwan@didiglobal.com}

\author{Xu Liu}
\affiliation{%
  \institution{Didichuxing Co., Ltd.}
  \city{Beijing}
  \country{China}}
\email{leoliuxu@didiglobal.com}

\author{Zhui Sun}
\affiliation{%
  \institution{Didichuxing Co., Ltd.}
  \city{Beijing}
  \country{China}}
\email{sunzhui@didiglobal.com}

\author{Zihao Lu}
\affiliation{%
  \institution{Didichuxing Co., Ltd.}
  \city{Beijing}
  \country{China}}
\email{luzihao@didiglobal.com}

\author{Li Ma}
\affiliation{%
  \institution{Didichuxing Co., Ltd.}
  \city{Beijing}
  \country{China}}
\email{malimarey@didiglobal.com}

\author{Hao Liu}
\authornote{Corresponding author.}
\affiliation{%
  \institution{The Hong Kong University of Science and Technology (Guangzhou)}
  \city{Guangzhou}
  \country{China}}
\email{liuh@ust.hk}

\renewcommand{\shortauthors}{Zirui Yuan et al.}

\begin{abstract}
Ride-hailing dispatch engines must continually adapt to changing demand, supply, and driver behavior while protecting multiple coupled business objectives.
In production, however, engine improvement still relies heavily on experts to identify an operating scenario, propose a policy change, validate it through offline replay, and advance it to an online A/B test.
Automating this loop directly is difficult because whole-engine edits to a mature system rarely improve all objectives without regressions, so positive optimization signals are sparse.
Remaining gains are concentrated in specific operating scenarios, yet which scenarios and policies to modify are unknown, and locally promising edits often conflict when integrated.
We formulate this task as constrained multiobjective dispatch engine evolution and propose DispatchEvolve.
In each round, Trace-Grounded Local Policy Evolution discovers scenario-specific opportunities from decision traces and replay outcomes, filters them with an opportunity critic, and evolves only the relevant policies under local guardrails to produce candidate policies.
Then, Pareto-Guided Global Engine Integration models interactions among these candidates, evaluates their combinations as complete engines, and maintains a cross-round Pareto archive of globally feasible engines.
From this archive, an assessment trained on historical A/B records ranks them for the next round or online test.
On held-out replay logs from four cities, DispatchEvolve is the only evaluated method to improve all six objectives in every city under the matched budget, with 0.350\% macro-average feasible improvement versus 0.088\% for the strongest baseline.
Across cities, it improves all six objectives on average after 15 equivalent engine evaluations, whereas the strongest baseline improves only five after 30.
In four production A/B tests, DispatchEvolve yields positive CR and GMV estimates in every city, with nominally significant single-city gains up to 1.07\% in CR, 1.32\% in GMV, and 0.97\% in AR, along with a 3.09\% DCAA reduction.
Project page: \url{https://dispatchevolve.github.io/}.
\end{abstract}

\ccsdesc[500]{Computing methodologies~Search methodologies}
\ccsdesc[500]{Applied computing~Transportation}
\ccsdesc[300]{Information systems~Data mining}

\keywords{Ride-Hailing Dispatch, LLM-Based Program Evolution, Multi-Objective Optimization, Automated Policy Evolution}

\maketitle

\section{Introduction}

Ride-hailing platforms continuously match a stream of incoming passenger orders to available drivers, and the quality of this matching jointly determines the experience of passengers, the earnings of drivers, and the efficiency of the marketplace.
In production, matching is carried out by a dispatch engine organized as a multi-stage pipeline that retrieves and filters candidate drivers, scores each order-driver pair by its predicted value, and performs global matching to assign orders to drivers~\cite{xu2018dispatch,tang2019dispatch}.
These stages jointly optimize coupled and partly conflicting business metrics, including the completion rate (CR), the answer ratio (AR), ETA, gross merchandise value (GMV), and the passenger and driver cancel-after-acceptance rates (PCAA and DCAA).
Production improvement is therefore a constrained multi-objective problem in which a candidate must improve at least one metric without degrading any of the others relative to the current engine.

In a ride-hailing marketplace, demand, supply, and driver behavior are non-stationary, shifting across morning and evening peaks, weekends, and one-off disruptions such as games and concerts~\cite{tong2017demand,qin2022rlreview}.
An engine tuned to one such regime does not remain effective in the next, so it must be improved continuously.
In current practice, however, this improvement is carried out by hand, one scenario at a time. Each change must be hypothesized, hand-balanced against every other metric, screened in offline replay, and validated by a multi-week online A/B test~\cite{kohavi2020trustworthy}.
This human-intensive workflow scales poorly because evaluating more candidate changes requires additional expert, engineering, and experimentation capacity, leaving many potentially valuable scenarios unexplored.

LLM-driven program evolution offers a promising way to automate the generation and iterative refinement of dispatch policies~\cite{funsearch,alphaevolve,openevolve,shinkaevolve}.
Unlike standard benchmarks with a single predefined objective and an unconstrained code space, however, directly applying whole-engine program evolution to a mature production dispatch engine exposes three fundamental challenges.

\begin{figure}[t]
\centering
\includegraphics[width=0.92\columnwidth]{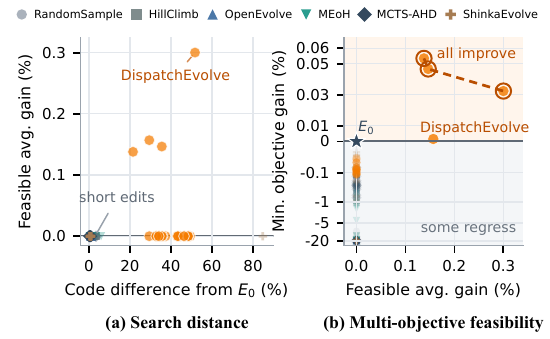}
\caption{\textbf{Search distance and multi-objective feasibility in a representative city (City~B).}
(a)~Baseline candidates remain near $E_0$, whereas DispatchEvolve explores
farther variants and finds positive feasible gains.
(b)~In this city, only DispatchEvolve attains positive feasible average and
minimum-objective gains.}
\Description{Two-panel comparison of dispatch-engine evolution methods. The left
panel relates code difference from the expert-tuned engine to feasible average
improvement. The right panel relates feasible average improvement to minimum
objective improvement. Existing methods are concentrated near short edits and
non-positive improvement, while DispatchEvolve reaches farther edits and the region
where all objectives improve.}
\label{fig:local-optimum-motivation}
\end{figure}

First, direct whole-engine evolution rarely produces a candidate that clearly improves the current engine.
Years of manual refinement have exhausted many broad improvements, leaving gains concentrated in narrow operating conditions that are diluted by unaffected traffic in full-data replay.
Conversely, edits broad enough to move aggregate metrics often improve one objective at the expense of another and fail a non-regression guardrail.
As shown in Figure~\ref{fig:local-optimum-motivation}, under the matched evaluation budget, baseline search methods remain concentrated near small edits of $E_0$ and rarely reach the region in which all six objectives improve, whereas DispatchEvolve reaches farther engine variants by composing scenario-scoped policy edits.
Second, high-value opportunities are difficult to discover and attribute across heterogeneous scenarios.
Dispatch performance varies widely across heterogeneous slices defined by time, location, supply-demand balance, and order type.
Because these slices are too numerous to inspect manually, engine-wide metrics readily mask localized performance losses.
Moreover, poor performance on a slice does not imply it can be improved by changing dispatch logic: a gap may reflect exogenous market conditions (e.g., severe driver shortage) rather than a fixable policy defect, and even a fixable gap often stems from multiple policy decisions.
Existing ride-hailing dispatch methods typically predefine a target such as scoring, matching, or repositioning~\cite{xu2018dispatch,tang2019dispatch,li2019meanfield,zhou2019marl,jin2019coride,qin2022rlreview}; they do not address how to identify an improvable scenario, choose the target objective, or attribute the gap to specific policies.
Third, the value of combining new policies cannot be inferred from their isolated gains.
An individual policy may improve some objectives while degrading others, yet complementary policies can offset those regressions and achieve a Pareto improvement unavailable to any one policy.
Because policies may overlap in scenarios, decision stages, or metrics, their joint effects can reinforce, duplicate, cancel, or conflict.
The resulting subset search grows exponentially, so finding globally valuable combinations within a fixed evaluation budget is difficult.
%

DispatchEvolve addresses these challenges by iterating over two connected stages.
The first stage, \emph{Trace-Grounded Local Policy Evolution}, discovers opportunities from decision traces by specifying a spatiotemporal scenario, a primary objective, and a relevant policy set.
An opportunity critic rejects unimprovable candidates, and a general LLM program optimizer evolves only the relevant policies for each accepted opportunity on scenario-specific replay under per-metric guardrails.
The second stage, \emph{Pareto-Guided Global Engine Integration}, represents conflicts and interactions among local candidates in a relation graph, uses a Pareto-guided combinatorial search to assemble complete engines, and re-evaluates each engine on full-data replay.
Feasible non-dominated engines enter a cross-round archive, from which an online-uplift assessment trained on historical A/B records selects the next incumbent after each round and the A/B-ready output after the final round.
The general program optimizer is thus only the mutation engine inside the first stage; DispatchEvolve supplies the trace-grounded opportunity discovery and guarded global integration around it.
We instantiate DispatchEvolve within a bounded editable scope of DiDi's production dispatch engine, while holding the rest of the engine fixed.
On held-out replay logs from four cities, DispatchEvolve is the only evaluated method to improve all six objectives in every city.
Across cities, it improves all six objectives on average after 15 equivalent engine evaluations, whereas the strongest baseline improves only five after 30.
In four production A/B tests, DispatchEvolve yields positive CR and GMV estimates in every city, with nominally significant single-city gains reaching 1.07\% in CR, 1.32\% in GMV, and 0.97\% in AR, alongside a 3.09\% DCAA reduction.

We make four contributions.
\begin{itemize}
    \item We formulate continuous dispatch-engine improvement as a constrained multi-objective dispatch-engine evolution problem and present DispatchEvolve, which decomposes direct whole-engine search into opportunity-scoped local evolution and Pareto-guided global integration.
    \item We propose Trace-Grounded Local Policy Evolution, which discovers optimization opportunities from decision traces by pairing a scenario with a primary objective and a relevant policy set, filters them with an LLM opportunity critic, and evolves only the selected policies on scenario-specific replay under per-metric guardrails.
    \item We propose Pareto-Guided Global Engine Integration. It represents candidate conflicts and interactions in a relation graph, uses a cross-round Pareto archive to guide combinatorial assembly, validates each complete engine under full-data non-regression, and ranks the surviving engines with an online-uplift assessment trained on historical \mbox{A/B experiments}.
    \item We validate DispatchEvolve on DiDi's production dispatch system via four-city offline replay, ablation and deployment-cost analyses, and four production A/B tests, demonstrating better multi-objective performance than the baselines under the same replay budget, modest offline cost with low serving overhead, and positive online CR and GMV gains across all~tested~cities.
\end{itemize}

\section{Problem Formulation}
\label{sec:problem}

\noindent\textbf{Dispatch engine.}
The optimization target is a runnable production codebase rather than a single model or parameter vector.
We represent a dispatch engine as
\begin{equation}
\label{eq:engine}
E=(P,L),\qquad E\in\mathcal{E},
\end{equation}
where $P$ is the pipeline structure that orders and routes policy execution, $L$ is the set of policy programs, and $\mathcal{E}$ is the search space of runnable engines within the allowed edit scope.
Each $p_k\in L$ implements one dispatch rule behind a stable interface, such as an eligibility filter that discards order-driver pairs whose ETA or detour distance exceeds a threshold, a driver-state filter that enforces workload and serving constraints, or a scoring rule that combines predicted acceptance, pickup cost, and order value into the score of a pair.
The allowed edit scope covers the policy programs in $L$, while the pipeline structure $P$ and the downstream matching service are held fixed, so every candidate engine remains runnable behind the same interfaces.
At each decision epoch, $E$ receives the pending orders and available drivers, retrieves and filters candidate drivers, scores each surviving order-driver pair, and passes its outputs to the downstream matching service that produces the assignment.
We call the complete replay record of one epoch, including its inputs, policy executions, and resulting assignment, a \emph{dispatch instance}; the replay logs defined below consist of such instances.
The formulation is stated at the engine level, while the reported instantiation operates on a bounded set of production policies.

\noindent\textbf{Inputs and data partition.}
A problem instance contains the initial production engine $E_0$, offline order-driver replay logs $D$, the business objectives $\mathcal{M}$, a record $H$ of historical online A/B experiments, and a maximum number of evolution rounds $R$.
The objective set is $\mathcal{M}=\{\mathrm{AR},\mathrm{CR},\mathrm{ETA},\mathrm{GMV},\mathrm{PCAA},\mathrm{DCAA}\}$.
Before search, $D$ is temporally partitioned into two disjoint sets.
The evolution set $D_{\mathrm{evo}}$ supports trace construction, opportunity discovery, local policy evolution, complete-engine evaluation, and archive updates.
The frozen test set $D_{\mathrm{test}}$ is not read during search and is used only to evaluate the selected engine afterward.
The historical record $H$ is separate from both replay sets and is used only to train the online-uplift assessment before evolution, as detailed in~Section~\ref{sec:preference-tuning}.

\noindent\textbf{Multi-objective performance.}
For any runnable candidate $E$ and replay subset $D'\subseteq D$, a shared evaluator returns the raw metric vector $\mathbf{m}(E;D')$, whose component for objective $j$ is $m_j(E;D')$. Because the objectives have different improvement directions, we orient each metric so that larger values are better and normalize it by a per-metric scale fixed before search. This gives the direction-unified performance vector $\widehat{\mathbf{m}}(E;D')$, with components $\widehat{m}_j(E;D')$ for $j\in\mathcal{M}$. The multi-objective performance change of $E$ relative to a reference engine $E_{\mathrm{ref}}$ is
\begin{equation}
\label{eq:mdelta}
\Delta\widehat{\mathbf{m}}(E,E_{\mathrm{ref}};D')
=\widehat{\mathbf{m}}(E;D')-\widehat{\mathbf{m}}(E_{\mathrm{ref}};D').
\end{equation}
Global evaluation uses $E_0$ as the reference, whereas local evolution compares a candidate with engine $E_r$ of the current round.

\noindent\textbf{Problem definition.}
We formalize continuous improvement as a \emph{constrained multi-objective dispatch engine evolution} problem.
Given $E_0$, $D_{\mathrm{evo}}$, and $\mathcal{M}$, we seek engines in $\mathcal{E}$ whose offline gains over $E_0$ are maximal under Pareto dominance,
\begin{equation}
\label{eq:obj}
\max_{E\in\mathcal{E}}\;\Delta\widehat{\mathbf{m}}(E,E_0;D_{\mathrm{evo}}),
\end{equation}
subject to global non-regression. We call an engine $E$ globally feasible if it is no worse than $E_0$ on every business objective,
\begin{equation}
\label{eq:nonreg}
\forall j\in\mathcal{M},\qquad
\Delta\widehat{m}_j(E,E_0;D_{\mathrm{evo}})\ge 0.
\end{equation}
This definition includes the reference engine $E_0$. A globally feasible engine is a \emph{feasible improvement} if it additionally improves at~least~one~objective,
\begin{equation}
\label{eq:improvement}
\exists j\in\mathcal{M},\qquad
\Delta\widehat{m}_j(E,E_0;D_{\mathrm{evo}})>0.
\end{equation}
DispatchEvolve initializes the Pareto performance archive (Section~\ref{sec:integration}) with $E_0$ and thereafter admits only feasible improvements.
At termination, the frozen online-uplift assessment trained from $H$ ranks the non-dominated engines in the final archive and returns the highest-ranked one as $E^{\star}$ for online A/B testing.

\noindent\textbf{Scenario granularity.}
Within $D_{\mathrm{evo}}$, a \emph{scenario} $s$ selects a subset $D_s\subseteq D_{\mathrm{evo}}$ of dispatch instances through observable conditions such as city, time band, supply-demand regime, and order type.
Scenarios are not given as problem inputs but are discovered from the incumbent engine's decision traces, as described in Section~\ref{sec:local}.


\begin{figure*}[t]
\centering
\includegraphics[width=0.94\textwidth]{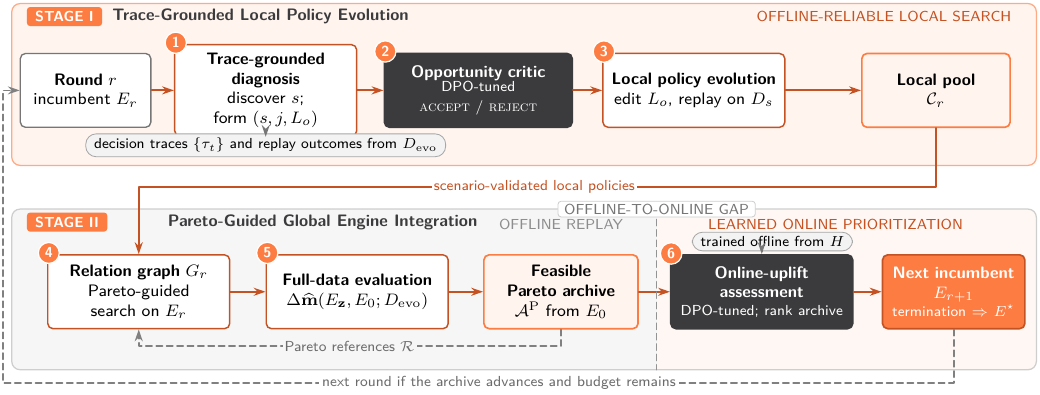}
\caption{\textbf{Overview of DispatchEvolve.} Stage~I discovers and locally
evolves trace-grounded opportunities. Stage~II assembles and validates complete
engines, maintains a cross-round Pareto archive, and selects the final A/B-ready engine.}
\Description{A two-lane diagram of DispatchEvolve. The upper lane is Stage 1:
an incumbent engine, its evolution-set decision traces, and replay outcomes pass
through trace-grounded opportunity discovery, a binary opportunity critic, local
policy evolution, and a local candidate pool. The lower lane is Stage 2:
candidates are assembled on the incumbent under a relation graph and Pareto
references from a cross-round archive, evaluated on full-data replay against the
initial engine, and admitted to the archive only when globally feasible and
non-dominated. A frozen online-uplift assessment trained from past online experiments
selects the next incumbent from the archive. A dashed line marks the
offline-to-online gap.}
\label{fig:framework}
\end{figure*}

\section{The DispatchEvolve Framework}
\label{sec:method}

\subsection{Overview}
\label{sec:overview}

Under a fixed evaluation budget, direct whole-engine search over coupled objectives yields too few feasible improvements to guide evolution. DispatchEvolve therefore runs for at most $R$ rounds, with $E_1=E_0$, and decomposes each round into two coupled stages. \emph{Trace-Grounded Local Policy Evolution} (Section~\ref{sec:local}) uses the incumbent $E_r$'s decision traces to discover scenario-specific opportunities and evolves the relevant policies against $E_r$ on $D_s$ under local guardrails. \emph{Pareto-Guided Global Engine Integration} (Section~\ref{sec:integration}) assembles the resulting candidates and evaluates complete engines against $E_0$ on $D_{\mathrm{evo}}$. Candidates satisfying global non-regression in~\eqref{eq:nonreg}, strict improvement in~\eqref{eq:improvement}, and the fixed operational checks are Pareto-filtered into the cross-round archive $\mathcal{A}^{\mathrm{P}}$. A frozen online-uplift assessment trained from $H$ selects $E_{r+1}$ from the archive, and the search stops when a round adds no new archive entry. Throughout evolution, only the policy programs in $L$ are editable while $P$ and the matching service remain fixed; the LLM proposes scenarios, opportunities, edits, relations, and compositions, whereas deterministic procedures govern runnability, replay metrics, eligibility, and Pareto dominance. Figure~\ref{fig:framework} summarizes the workflow.

\subsection{Trace-Grounded Local Policy Evolution}
\label{sec:local}

This stage addresses improvable target discovery and sparse feasible feedback. It first discovers intervention targets from the engine's own behavior and then turns each accepted target into a localized search under coupled guardrails. Here, a \emph{decision trace} is the structured execution record produced by the dispatch engine for one dispatch instance. Running $E_r$ on $D_{\mathrm{evo}}$ records the observable input context, the policies invoked by the engine in execution order, their outputs, and the resulting assignment. For dispatch instance $t$, let $x_t$ denote its observable context, which may include pending orders, available drivers, time, location, and marketplace conditions. Let $y_{t,k}$ denote the output of policy $p_k$, such as a filtering decision, candidate score, or routing decision, and let $a_t$ denote the resulting assignment. The decision trace is
\begin{equation}
\label{eq:trace}
\tau_t=\Bigl(
x_t,\,
(p_1,y_{t,1})\rightarrow(p_2,y_{t,2})\rightarrow\cdots
\rightarrow(p_{K_t},y_{t,K_t}),\,
a_t
\Bigr),
\end{equation}
where $K_t$ is the number of policies executed for instance $t$. The trace captures how the input passes through the engine and leads to the final assignment. It does not by itself contain the business metrics. DispatchEvolve therefore joins the traces with replay outcomes to construct scenario summaries containing coverage, multiobjective performance, and policy execution statistics. These summaries reveal which policies were active in scenarios exhibiting a performance gap and narrow the set of plausible intervention targets.

The method maintains a cross-round scenario memory $M_r$ storing analyses of discovered scenarios and outcomes of previous evolution attempts, allowing each round to build on earlier evidence. From the current traces and $M_r$, the language model proposes \emph{scenario partition rules}; each rule selects a scenario $s$ as defined in Section~\ref{sec:problem}, from which DispatchEvolve computes its coverage, multi-objective performance, and policy execution statistics. Given a scenario summary, the model proposes which objective is most worth improving and which active policies are plausible intervention targets for that objective. That proposal is an \emph{opportunity} $o=(s,j,L_o)$ with $L_o\subseteq L$, specifying the scenario $s$, the target objective $j$, and the related policy set $L_o$ to modify from $L$. The proposer is allowed to be optimistic, because a separate \emph{opportunity critic} makes the improvability judgment: since a low metric can reflect an intrinsically hard scenario rather than a fixable one, the critic examines the triple against the scenario evidence, the size of the performance gap, and $L_o$, and returns \texttt{ACCEPT} or \texttt{REJECT}; only accepted opportunities proceed to evolution. 
Whether accepted or not, the scenario's analysis is written back to memory, and the accepted opportunities form the round set $\mathcal{O}_r$. The per-round opportunity budget limits how many accepted opportunities proceed to \mbox{local evolution}.

For $o=(s,j,L_o)$, local evolution edits only the related policies $L_o$ while holding the pipeline structure $P$ and every policy outside $L_o$ fixed, producing a local candidate engine $E'$. Measured on the scenario subset $D_s$, its effect is the scenario-level change $\Delta\widehat{\mathbf{m}}(E',E_r;D_s)=\widehat{\mathbf{m}}(E';D_s)-\widehat{\mathbf{m}}(E_r;D_s)$. The search is to push the main objective as high as possible, subject to every other objective staying within a single unified non-regression tolerance $\rho$:
\begin{equation}
\label{eq:local}
\begin{aligned}
\max_{E'}\quad &\Delta\widehat{m}_j(E',E_r;D_s)\\
\text{s.t.}\quad
&\Delta\widehat{m}_g(E',E_r;D_s)\ge-\rho,
\quad \forall g\in\mathcal{M},\ g\ne j.
\end{aligned}
\end{equation}
This local constraint is looser than the global non-regression rule in~\eqref{eq:nonreg}: $\rho$ allows bounded trade-offs within a scenario, while zero regression against $E_0$ is enforced on every assembled engine in Section~\ref{sec:integration}. Starting from the incumbent's code, an LLM-driven genetic program-evolution loop runs within a local budget $B_o$, repeatedly selecting parents and references, mutating the policy code, replaying on $D_s$, and reading back the multi-objective result. A run \emph{succeeds} when it satisfies~\eqref{eq:local} with a strictly positive gain on $j$. Only successful runs produce local policy candidates; failed runs produce no candidate, but their diagnostics and replay outcomes are retained in $M_{r+1}$. Each successful result is recorded as \mbox{the four-tuple}
\begin{equation}
\label{eq:candidate}
c_i=\bigl(s_i,\ j_i,\ L_i',\ \Delta\widehat{\mathbf{m}}(E_i',E_r;D_{s_i})\bigr),
\end{equation}
namely its scenario $s_i$, main objective $j_i$, evolved policy set $L_i'$, and scenario-level change, where $E_i'$ is $E_r$ with $L_i'$ substituted for $L_o$. The candidates from all accepted opportunities form the candidate set $\mathcal{C}_r$, and analyses become the next round's memory $M_{r+1}$.

\subsection{Pareto-Guided Global Engine Integration}
\label{sec:integration}

This stage addresses reliable composition and deployment prioritization. A policy that helped in isolation need not survive combination with the others, nor extrapolate online. To capture interactions among the round candidates $\mathcal{C}_r=\{c_1,\dots,c_n\}$, the language model builds a candidate relation graph $G_r$. Each node records one candidate's scenario, main objective, evolved policies, and scenario-level change; each edge types how a pair interacts. A \emph{hard conflict} joins two candidates that cannot coexist, for example because their edits are mutually exclusive or their required order is unsatisfiable. A \emph{soft interaction} joins two candidates that may influence each other through an overlapping scenario, a shared policy, or a shared metric, so their joint effect can be trusted only after a complete-engine replay. A \emph{conflict-free} pair exhibits no structural or semantic conflict, which still does not make their gains additive. The graph rules out invalid combinations up front and marks interacting pairs for full-engine verification.

Given this typed space, integration becomes a constrained combinatorial multi-objective search over which candidates to install together. A binary vector $\mathbf{z}\in\{0,1\}^n$ names a subset of $\mathcal{C}_r$, and the integration operator $\Gamma$ realizes that choice by installing each selected candidate's evolved policies at the pipeline positions of the policies they replace, yielding a complete candidate engine
\begin{equation}
\label{eq:integrate}
E_{\mathbf{z}}=\Gamma(E_r,\mathcal{C}_r,\mathbf{z});
\end{equation}
at serving time, whenever the engine detects that an input matches a selected candidate's scenario, that position runs the candidate's evolved policy. The relation graph constrains which vectors are admissible: every hard conflict $(c_i,c_\ell)$ imposes $z_i+z_\ell\le 1$, and $\mathcal{Z}_r$ collects the combinations that satisfy all such constraints. Over this feasible set the search maximizes the full-data multi-objective change of the assembled engine against the baseline $E_0$,
\begin{equation}
\label{eq:combsearch}
\max_{\mathbf{z}\in\mathcal{Z}_r}\ \Delta\widehat{\mathbf{m}}(E_{\mathbf{z}},E_0;D_{\mathrm{evo}}),
\end{equation}
read under Pareto dominance, so a vector is preferred when its engine improves the objective profile without conceding any coordinate. Because local gains are not additive once policies are combined, each $E_{\mathbf{z}}$ is evaluated on the full evolution set $D_{\mathrm{evo}}$ instead of summing local metrics.

The feasible set can still be exponential, so the language model is guided toward promising combinations rather than left to enumerate the $2^n$ subsets. Before each proposal it receives a reference set $\mathcal{R}$ of at most $N_{\mathcal{R}}$ entries, drawn from the cross-round Pareto performance archive $\mathcal{A}^{\mathrm{P}}$ of globally feasible engines evaluated. To rank archived engines by how much objective space they cover, hypervolume is computed against a single point fixed for the whole search; since the baseline satisfies $\Delta\widehat{\mathbf{m}}(E_0,E_0;D_{\mathrm{evo}})=\mathbf{0}$, that reference point sits one tolerance below it on every objective,
\begin{equation}
\label{eq:rhv}
\mathbf{r}_{\mathrm{HV}}=\Delta\widehat{\mathbf{m}}(E_0,E_0;D_{\mathrm{evo}})-\rho\mathbf{1}=-\rho\mathbf{1},
\end{equation}
so every non-regressing engine contributes positive volume and the tolerance $\rho$ sets a common floor across objectives. When the archive's non-dominated set fits within $N_{\mathcal{R}}$, all of it is used; otherwise $\mathcal{R}$ is assembled in two passes. First, for each objective it takes the archived engine best on that objective, so every objective direction is shown to the model. Second, it fills the remaining slots by decreasing hypervolume contribution, the volume an engine alone adds to the archive,
\begin{equation}
\label{eq:hvc}
\Delta\mathrm{HV}(E)=\mathrm{HV}\bigl(\mathcal{A}^{\mathrm{P}};\mathbf{r}_{\mathrm{HV}}\bigr)-\mathrm{HV}\bigl(\{E'\in\mathcal{A}^{\mathrm{P}}\mid E'\ne E\};\mathbf{r}_{\mathrm{HV}}\bigr),
\end{equation}
where $\mathrm{HV}(\cdot;\mathbf{r}_{\mathrm{HV}})$ is the dominated hypervolume above the fixed reference point~\eqref{eq:rhv}, so a large $\Delta\mathrm{HV}(E)$ marks an engine whose trade-off the rest of the archive cannot recover; structural difference breaks ties, so that near-duplicate combinations do not crowd out distinct trade-offs. Guided by $\mathcal{R}$, by $G_r$, and by the offline feedback accumulated so far, the model proposes relation-feasible combinations meant to exploit complementarities and extend the archive with new non-dominated trade-offs.

The archive admits an engine only when it is both feasible and a genuine advance, keeping the reference set clean of regressions and redundancies. One evaluated engine $E$ Pareto-dominates another $E'$, written $E\succ_{P}E'$, when its change over $E_0$ is no worse on every objective and strictly better on at least one,
\begin{equation}
\label{eq:pareto}
\begin{aligned}
E\succ_{P}E'\ \Longleftrightarrow\ &\bigl(\forall j,\ \Delta\widehat{m}_j(E,E_0;D_{\mathrm{evo}})\ge\Delta\widehat{m}_j(E',E_0;D_{\mathrm{evo}})\bigr)\\
&\wedge\ \bigl(\exists j,\ \Delta\widehat{m}_j(E,E_0;D_{\mathrm{evo}})>\Delta\widehat{m}_j(E',E_0;D_{\mathrm{evo}})\bigr).
\end{aligned}
\end{equation} For every archive-eligible engine $E$, DispatchEvolve sets $\mathcal{A}^{\mathrm{P}}\leftarrow\mathrm{nd}\bigl(\mathcal{A}^{\mathrm{P}}\cup\{E\}\bigr)$. All other evaluated engines leave the archive unchanged. The archive is initialized with $E_0$ before the first round and persists across rounds, so its trade-offs accumulate over the whole run and seed every subsequent reference selection.

Feasibility on $D_{\mathrm{evo}}$ certifies an engine only against the replay evidence used during evolution. Because replay cannot observe online distribution shift or long-horizon feedback, the deployment question is handled by a separate assessment. At the end of each round, the frozen assessment model $\pi_{\theta_{\mathrm{up}}}$ ranks the non-dominated engines in $\mathcal{A}^{\mathrm{P}}$ by their estimated online-uplift potential. Writing $\operatorname{Rank}_{\theta_{\mathrm{up}}}$ for the pairwise-aggregated ordering defined in Section~\ref{sec:preference-tuning}, the next incumbent is its first element,
\begin{equation}
\label{eq:select}
E_{r+1}
=\operatorname{Top}\!\left(
\operatorname{Rank}_{\theta_{\mathrm{up}}}
\bigl(\mathrm{nd}(\mathcal{A}^{\mathrm{P}})\bigr)\right),
\end{equation}
where $\mathrm{nd}(\cdot)$ returns the non-dominated set. At termination, the engine selected from the final archive by this rule is the delivered output $E^{\star}$. Historical records $H$ are used to train $\pi_{\theta_{\mathrm{up}}}$ offline, not supplied during this ranking step. This assessment does not alter the objective vector or Pareto dominance; it only prioritizes which offline-feasible engine proceeds to the next round or online A/B~testing.


Consider $T$ trials, each running both stages once. Given any history of failed trials, suppose Stage~I has probability at least $p_{\mathrm{loc}}>0$ of producing a pool from which a feasible improvement over $E_0$ can be assembled. Given that history and any such pool, suppose Stage~II finds and validates one with probability at least $p_{\mathrm{P}}>0$. Each trial then fails with conditional probability at most $1-p_{\mathrm{loc}}p_{\mathrm{P}}$. By the chain rule, the probability of success within $T$ trials is at least $1-(1-p_{\mathrm{loc}}p_{\mathrm{P}})^T$.

\subsection{Offline Preference Tuning}
\label{sec:preference-tuning}

We fine-tune separate Qwen3-8B models for the two roles using Direct Preference
Optimization (DPO)~\cite{rafailov2023dpo} (Appendix~\ref{app:dpo-objective}). Tuning is performed once before
evolution; the resulting models remain frozen, and the supervision trials
never enter the reported candidate pools or Pareto archive.

\textbf{Opportunity critic.}
We construct its preference data by sampling candidate scenarios and, within each scenario, treating each business metric in turn as the primary objective. The prompt contains the opportunity $(s,j,L_o)$ together with its scenario distribution, performance gap, and policy evidence. During offline data construction, we run the corresponding local evolution to obtain outcome-based supervision. If evolution achieves a strictly positive gain on $j$ while satisfying the guardrails in~\eqref{eq:local}, \texttt{ACCEPT} is preferred to \texttt{REJECT}; otherwise the preference is reversed. Successful and failed trials sampled across scenarios enlarge the preference set and expose the critic to both improvable and intrinsically difficult slices. The tuned critic is used only as the Stage~I gate and does not score policy code.

\textbf{Online-uplift assessment.}
We construct a second preference set from historical A/B tests $H$. Each example combines an experiment's marketplace distribution and data characteristics with the tested dispatch-engine policy design and its observed online outcome. For each comparable pair, the preferred engine is the one favored by the original production decision after jointly considering the realized multi-metric changes, statistical significance, and operational guardrails; pairs without an unambiguous historical preference are excluded. These labels preserve the platform's multi-objective deployment judgment instead of introducing a new scalarization of online metrics.

At inference, the frozen model compares every pair of feasible, non-dominated engines under the same pre-deployment context. Let $\mathcal{S}_r=\mathrm{nd}(\mathcal{A}^{\mathrm{P}})$ and let $v_{\theta_{\mathrm{up}}}(E,E')\in\{E,E'\}$ denote the model's preferred engine. We assign each engine the pairwise win count
\begin{equation}
\label{eq:uplift-rank}
w_{\theta_{\mathrm{up}}}(E)
=\sum_{\substack{E'\in\mathcal{S}_r\\E'\ne E}}
\mathbb{I}\!\left[v_{\theta_{\mathrm{up}}}(E,E')=E\right].
\end{equation}
$\operatorname{Rank}_{\theta_{\mathrm{up}}}(\mathcal{S}_r)$ orders engines by decreasing $w_{\theta_{\mathrm{up}}}(E)$, with ties broken by hypervolume contribution~\eqref{eq:hvc} and then by a fixed engine identifier. Equation~\eqref{eq:select} advances its top-ranked engine. Historical online outcomes thus supervise how to prioritize offline-feasible candidates, while offline replay remains solely responsible for feasibility and Pareto dominance.

\section{Experiments}
\label{sec:experiments}
\label{sec:exp}

\subsection{Experimental Setup}
\label{sec:experimental-setup}
\label{sec:exp:setup}

\subsubsection{Datasets}

We use two consecutive weeks of real-world dispatch logs from four Brazilian cities with heterogeneous marketplace scales and dispatch densities: the first week is the evolution set $D_{\mathrm{evo}}$, and the second is the held-out test set $D_{\mathrm{test}}$. Production A/B tests cover Cities A and B and two additional anonymized markets, Cities E and F; absolute business volumes are withheld.

\subsubsection{Evaluation Metrics}

DiDi's replay simulator evaluates historical orders and driver availability, and all results are relative to the city-specific production engine $E_0$. The six objectives are completion rate (CR), answer ratio (AR), GMV, ETA, passenger cancel after acceptance (PCAA), and driver cancel after acceptance (DCAA); signs are direction-aligned so that positive values always indicate improvement. Feasible average improvement (FAI) is their arithmetic mean when all six improvements are strictly positive and broadcast rate (BR) degrades by less than $0.5\%$; it is zero otherwise. BR is a feasibility constraint and is not averaged into FAI.

\subsubsection{Baselines}

We compare against six LLM-based program-evolution methods: RandomSample, HillClimb, MEoH, MCTS-AHD, OpenEvolve, and ShinkaEvolve (Appendix~\ref{app:baseline-mechanisms}). In each city, all methods optimize the same production dispatch-engine code $E_0$ using the same base LLM (Gemini 3 Flash with default API parameters) and replay simulator under a shared budget cap of 30 equivalent full-engine replay evaluations (or 24 hours), where DispatchEvolve's scenario-scoped local replays are counted proportionally by scenario size; due to scenario-scoped local evolution, DispatchEvolve uses more LLM calls under this replay budget.

\begin{table*}[!t]
\centering
\caption{Held-out offline performance across four Brazilian cities. Values are
direction-aligned relative changes (\%) from $E_0$. FAI is zero unless all six
objectives strictly improve and the BR change exceeds $-0.5\%$.}
\label{tab:offline-results}
\label{tab:main}
\renewcommand{\arraystretch}{0.83}
\begin{tabular*}{\textwidth}{@{\extracolsep{\fill}}llrrrrrrr@{}}
\toprule
City & Method & FAI & CR & AR & GMV & ETA & PCAA & DCAA \\
\midrule
\multirow{7}{*}{City A}
 & RandomSample & $+0.000$ & $+0.065$ & $+0.046$ & $+0.010$ & $-0.030$ & $-0.083$ & $+0.005$ \\
 & HillClimb & $+0.000$ & $+0.263$ & $+0.272$ & $+0.184$ & $-0.702$ & $-0.871$ & $-0.361$ \\
 & OpenEvolve & $+0.352$ & $+0.656$ & $+0.511$ & $+0.024$ & $+0.191$ & $+0.003$ & $+0.729$ \\
 & MEoH & $+0.000$ & $+0.328$ & $+0.196$ & $-0.079$ & $-0.074$ & $-0.173$ & $+0.780$ \\
 & MCTS-AHD & $+0.000$ & $+0.646$ & $+0.720$ & $+0.211$ & $-0.695$ & $-0.850$ & $-0.216$ \\
 & ShinkaEvolve & $+0.000$ & $-0.113$ & $-0.047$ & $-0.003$ & $+0.164$ & $-0.082$ & $-0.042$ \\
 & \textbf{DispatchEvolve} & $\mathbf{+0.616}$ & $+1.193$ & $+1.475$ & $+0.290$ & $+0.011$ & $+0.149$ & $+0.578$ \\
\cmidrule(lr){1-9}
\multirow{7}{*}{City B}
 & RandomSample & $+0.000$ & $+0.295$ & $+0.241$ & $-0.033$ & $+0.075$ & $-0.207$ & $+0.261$ \\
 & HillClimb & $+0.000$ & $+0.605$ & $+0.463$ & $-0.031$ & $-0.093$ & $-0.459$ & $+0.929$ \\
 & OpenEvolve & $+0.000$ & $+0.203$ & $+0.139$ & $-0.034$ & $-0.012$ & $-0.115$ & $+0.387$ \\
 & MEoH & $+0.000$ & $+0.706$ & $+0.635$ & $+0.043$ & $-0.137$ & $-0.446$ & $+0.468$ \\
 & MCTS-AHD & $+0.000$ & $+0.206$ & $-0.023$ & $-0.076$ & $+0.021$ & $-0.376$ & $+2.120$ \\
 & ShinkaEvolve & $+0.000$ & $+0.238$ & $+0.138$ & $-0.030$ & $+0.115$ & $-0.219$ & $+0.778$ \\
 & \textbf{DispatchEvolve} & $\mathbf{+0.300}$ & $+0.717$ & $+0.459$ & $+0.032$ & $+0.125$ & $+0.084$ & $+0.384$ \\
\cmidrule(lr){1-9}
\multirow{7}{*}{City C}
 & RandomSample & $+0.000$ & $-0.063$ & $-0.105$ & $-0.164$ & $+0.200$ & $-0.014$ & $+0.355$ \\
 & HillClimb & $+0.000$ & $+0.170$ & $+0.169$ & $+0.038$ & $-0.044$ & $-0.155$ & $+0.243$ \\
 & OpenEvolve & $+0.000$ & $+0.766$ & $+0.628$ & $-0.282$ & $-0.180$ & $-0.386$ & $+0.853$ \\
 & MEoH & $+0.000$ & $+0.177$ & $+0.241$ & $+0.123$ & $-0.336$ & $-0.472$ & $+0.630$ \\
 & MCTS-AHD & $+0.000$ & $+0.000$ & $+0.000$ & $+0.000$ & $+0.000$ & $+0.000$ & $+0.000$ \\
 & ShinkaEvolve & $+0.000$ & $+0.702$ & $+0.575$ & $-0.044$ & $-0.257$ & $-0.153$ & $+0.340$ \\
 & \textbf{DispatchEvolve} & $\mathbf{+0.195}$ & $+0.204$ & $+0.209$ & $+0.018$ & $+0.367$ & $+0.085$ & $+0.285$ \\
\cmidrule(lr){1-9}
\multirow{7}{*}{City D}
 & RandomSample & $+0.000$ & $+0.171$ & $+0.185$ & $-0.034$ & $-0.002$ & $-0.165$ & $+0.178$ \\
 & HillClimb & $+0.000$ & $+0.336$ & $+0.461$ & $-0.052$ & $-0.189$ & $-0.419$ & $+0.393$ \\
 & OpenEvolve & $+0.000$ & $-0.060$ & $+0.091$ & $-0.035$ & $+0.033$ & $-0.100$ & $+0.134$ \\
 & MEoH & $+0.000$ & $-0.058$ & $-0.079$ & $-0.023$ & $-0.043$ & $-0.107$ & $+0.133$ \\
 & MCTS-AHD & $+0.000$ & $+0.012$ & $+0.084$ & $-0.056$ & $-0.063$ & $-0.047$ & $+0.616$ \\
 & ShinkaEvolve & $+0.000$ & $+0.005$ & $+0.005$ & $+0.006$ & $-0.023$ & $+0.004$ & $+0.016$ \\
 & \textbf{DispatchEvolve} & $\mathbf{+0.290}$ & $+0.124$ & $+0.706$ & $+0.395$ & $+0.022$ & $+0.196$ & $+0.299$ \\
\bottomrule
\end{tabular*}
\renewcommand{\arraystretch}{1}
\end{table*}

\subsection{Overall Offline Effectiveness}
\label{sec:offline-effectiveness}
\label{sec:exp:main}

Table~\ref{tab:offline-results} reports the test-set results of all methods.
The central result is the consistency of joint improvement across cities:
under the evaluated budget and LLM configuration, DispatchEvolve yields a positive change in every objective in all four cities.
Among the baselines, only OpenEvolve satisfies the same criterion, reaching
$0.352\%$ FAI in City A, which is $0.264$ percentage points below
DispatchEvolve's $0.616\%$; no baseline does so in the other three cities.
The production dispatch engine already provides a strong initial solution,
making it difficult for existing methods to find a better solution through
nearby edits.

\begin{figure}[t]
\centering
\includegraphics[width=0.78\columnwidth]{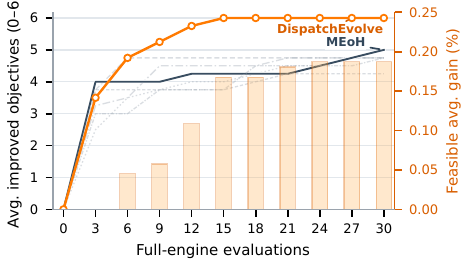}
\Description{Offline evaluation efficiency curves and macro-average FAI across four city datasets.}
\caption{Four-city mean improved-objective count and FAI.}
\label{fig:evaluation-efficiency}
\end{figure}

Figure~\ref{fig:evaluation-efficiency} further compares four-city evaluation
efficiency under the matched replay budget. At each evaluation checkpoint, the curves
report the four-city mean of the best-so-far improved-objective count among
BR-compliant engines along the search trajectory, counting scenario-scoped local replays proportionally as equivalent full-engine evaluations. DispatchEvolve reaches all six objectives by the 15th equivalent
full-engine evaluation checkpoint, whereas the strongest baseline reaches five after 30.
Its macro-average FAI becomes positive after six equivalent evaluations and increases from
$0.045\%$ to $0.187\%$ by the 24th checkpoint, showing continued gains once feasibility is
reached.

\subsection{Ablation Study}
\label{sec:ablation}
\label{sec:exp:ablation}

We evaluate six variants of DispatchEvolve on City A.
\textbf{w/o Critic Fine-tuning} replaces the fine-tuned opportunity critic with Gemini 3
Flash.
\textbf{w/o Trace Evidence} removes the decision-trace information of the
dispatch engine from opportunity discovery and evaluation while retaining the
validated editable policy scope.
\textbf{w/o Opportunity Critic} admits every structurally valid opportunity
without semantic quality filtering.
\textbf{w/o Combination LLM} replaces LLM-based composition with a
deterministic greedy strategy based on local objective gains.
\textbf{w/o Candidate Relations} removes the explicit hard-conflict and
soft-interaction relations used during composition and integration.
\textbf{w/o Pareto References} withholds previously evaluated Pareto solutions
from the combination LLM while preserving archive maintenance and incumbent
selection. All variants otherwise retain the full DispatchEvolve pipeline.

\begin{figure}[t]
\centering
\includegraphics[width=0.78\columnwidth]{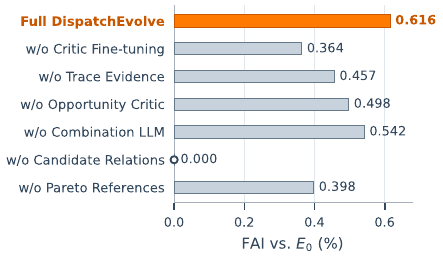}
\Description{Horizontal bar chart comparing the feasible average improvement of Full DispatchEvolve and six component ablations on City A.}
\caption{City A component ablation measured by FAI.}
\label{fig:ablation}
\end{figure}

Full DispatchEvolve attains an FAI of $0.616\%$, outperforming every ablated
variant. Removing candidate relations reduces FAI to zero, while greedy
composition reaches $0.542\%$, demonstrating the value of explicit relation
modeling and relation-aware LLM composition. Replacing the fine-tuned opportunity critic
with Gemini 3 Flash reduces FAI to $0.364\%$; removing the opportunity critic
and trace evidence lowers it to $0.498\%$ and $0.457\%$, respectively,
supporting critic fine-tuning, opportunity filtering, and trace grounding.
Withholding Pareto references further reduces FAI to $0.398\%$, confirming the
value of prior trade-offs during global composition.

\subsection{In-depth Analysis}
\label{sec:in-depth-analysis}

\subsubsection{Opportunity Improvability and Critic Accuracy}

\begin{figure}[t]
\centering
\includegraphics[width=0.76\columnwidth]{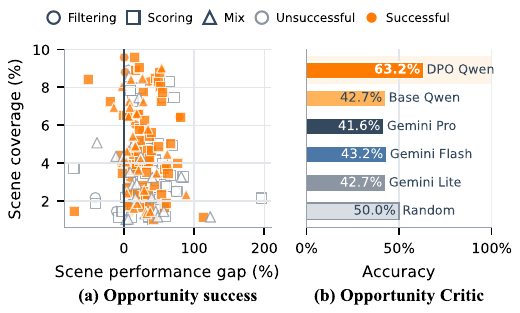}
\Description{Scene performance gap and coverage for successful and unsuccessful Opportunities, together with Opportunity Critic decision accuracy.}
\caption{Opportunity outcomes and Critic accuracy.}
\label{fig:opportunity-characteristics}
\end{figure}

Across all completed diagnostic runs in the four cities, DispatchEvolve
discovers 982 unique opportunities. The opportunity critic retains 771, of
which 560 undergo local search and 335 succeed, giving an overall success rate
of $59.8\%$.
Figure~\ref{fig:opportunity-characteristics}(a) characterizes each opportunity
by its target-metric performance gap and scenario coverage. A positive gap
means that the scenario underperforms the engine-wide value, while coverage is
the fraction of dispatch batches captured by the scenario. Successful and
unsuccessful opportunities overlap across both dimensions, showing that
neither a large target-metric gap nor broad coverage alone predicts local-search
success.
Panel~(b) shows that the DPO-tuned critic more accurately distinguishes
improvable opportunities from apparent performance gaps than the untuned and
general-purpose critics or random decisions.
Overall, a large metric gap alone does not guarantee that a scenario can be
improved by policy edits; local replay remains the definitive check of edit
effectiveness.

\subsubsection{Global Feasibility through Composition}

\begin{figure}[t]
\centering
\includegraphics[width=0.76\columnwidth]{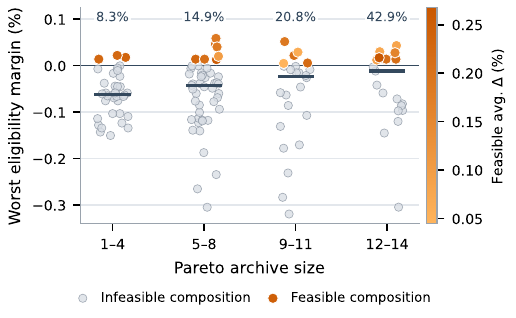}
\Description{Worst eligibility margins of feasible and infeasible full-composition evaluations grouped by the size of the Pareto reference archive before proposal; color encodes FAI for feasible compositions.}
\caption{Engine feasibility by Pareto archive size.}
\label{fig:global-composition}
\end{figure}

Successful local searches provide policy edits for global composition. We
analyze all 147 full-composition evaluations from the completed diagnostic
runs. A composition is feasible when all six objectives improve strictly and
BR degradation is strictly below $0.5\%$, consistent with
Section~\ref{sec:experimental-setup}. Only 25 compositions ($17.0\%$) satisfy
both requirements. Figure~\ref{fig:global-composition} focuses on the 128
evaluations proposed while the Pareto archive contained 1--14 entries; 24 of
these compositions are feasible.
As the Pareto archive grows from 1--4 to 12--14 entries, the feasibility rate
rises from $8.3\%$ to $42.9\%$, while the median worst feasibility margin moves
from $-0.062\%$ to $-0.012\%$. Thus, the probability of proposing a feasible
engine rises with archived Pareto references (see Appendix~\ref{app:policy-trace-case-study}
for a policy-trace case study).

\begin{table*}[t]
\centering
\caption{Production A/B-test raw changes from $E_0$ (\%, arrows show improvement
directions; cf.\ direction-aligned Table~\ref{tab:offline-results}). Parentheses
give $p$-values; bold marks nominal significance.}
\label{tab:production-ab}
\renewcommand{\arraystretch}{0.82}
\begin{tabular*}{\textwidth}{@{\extracolsep{\fill}}llcccc@{}}
\toprule
Stakeholder & Metric & City A & City B & City E & City F \\
\midrule
\multirow{3}{*}{Platform}
 & Completion rate (CR) $\uparrow$
 & $\mathbf{+0.72}^{*}$ $(0.0191)$
 & $+0.58$ $(0.1477)$
 & $\mathbf{+1.07}^{**}$ $(0.0010)$
 & $+0.46$ $(0.2870)$ \\
 & GMV $\uparrow$
 & $\mathbf{+1.32}^{***}$ $(0.0004)$
 & $+0.18$ $(0.7497)$
 & $\mathbf{+0.94}^{**}$ $(0.0032)$
 & $+0.48$ $(0.3110)$ \\
 & Broadcast rate (BR) $\uparrow$
 & $+0.20$ $(0.2555)$
 & $-0.27$ $(0.3520)$
 & $+0.20$ $(0.0781)$
 & $+0.22$ $(0.2505)$ \\
\midrule
\multirow{2}{*}{Driver}
 & Answer ratio (AR) $\uparrow$
 & $+0.49$ $(0.1720)$
 & $+0.51$ $(0.1206)$
 & $\mathbf{+0.97}^{***}$ $(0.0002)$
 & $+0.37$ $(0.1441)$ \\
 & DCAA $\downarrow$
 & $\mathbf{-3.09}^{**}$ $(0.0074)$
 & $+1.04$ $(0.6833)$
 & $+1.98$ $(0.2855)$
 & $-0.82$ $(0.7384)$ \\
\midrule
\multirow{2}{*}{Passenger}
 & ETA $\downarrow$
 & $\mathbf{+0.82}^{***}$ $(0.0003)$
 & $-0.71$ $(0.0562)$
 & $-0.03$ $(0.9270)$
 & $+0.32$ $(0.5541)$ \\
 & PCAA $\downarrow$
 & $-0.80$ $(0.6153)$
 & $-0.73$ $(0.5101)$
 & $+0.03$ $(0.9896)$
 & $-0.01$ $(0.9961)$ \\
\bottomrule
\end{tabular*}
\renewcommand{\arraystretch}{1}
\parbox{\textwidth}{
$^{*}p<0.05$, $^{**}p<0.01$, and $^{***}p<0.001$.}
\end{table*}

\subsection{Base-LLM Sensitivity and Deployment Cost}
\label{sec:deployment-cost}

We first test sensitivity to the general Base LLM across three Gemini models using four-city macro-average FAI, while keeping DispatchEvolve's Qwen3-8B DPO opportunity critic fixed. As reported in Table~\ref{tab:base-llm-sensitivity}, DispatchEvolve is the only evaluated method to achieve positive FAI under all three Base LLMs and leads every model column, including the lightweight Gemini 3.1 Flash Lite.

\begin{table}[t]
\centering
\caption{Base-LLM sensitivity in four-city macro FAI (\%).}
\label{tab:base-llm-sensitivity}
\small
\renewcommand{\arraystretch}{0.82}
\begin{tabular}{@{}lrrr@{}}
\toprule
Method & \shortstack{Gemini 3\\Flash} & \shortstack{Gemini 3.1\\Flash Lite} & \shortstack{Gemini 3.1\\Pro} \\
\midrule
\textbf{DispatchEvolve} & $\mathbf{+0.350}$ & $\mathbf{+0.193}$ & $\mathbf{+0.294}$ \\
RandomSample & $+0.000$ & $+0.000$ & $+0.129$ \\
HillClimb & $+0.000$ & $+0.000$ & $+0.000$ \\
MEoH & $+0.000$ & $+0.000$ & $+0.000$ \\
MCTS-AHD & $+0.000$ & $+0.000$ & $+0.037$ \\
OpenEvolve & $+0.088$ & $+0.000$ & $+0.100$ \\
ShinkaEvolve & $+0.000$ & $+0.000$ & $+0.063$ \\
\bottomrule
\end{tabular}
\renewcommand{\arraystretch}{1}
\end{table}

We further evaluate deployment practicality through the one-time offline expenditure
required to evolve an engine and the latency overhead of serving the evolved
engine. Table~\ref{tab:deployment-cost} reports one complete matched-budget
run for each of the four offline cities.
Using Gemini 3 Flash Standard pricing, the runs cost USD 103.32--115.37 per
city and complete within 11 hours 37 minutes. These LLM costs are incurred
offline and do not enter the serving path. On the same machine and identical
test data, mean serving latency changes by $0.68\%$--$4.98\%$ (macro average:
$3.09\%$). Because this one-time offline cost is modest while deployment gains
recur with production traffic, serving and evolution overhead remain low.

\begin{table}[t]
\centering
\caption{Offline evolution cost and serving latency vs. $E_0$.}
\label{tab:deployment-cost}
\small
\renewcommand{\arraystretch}{0.82}
\begin{tabular}{@{}lrrrrr@{}}
\toprule
City & Calls & Tokens (M) & Time & Cost (USD) & Latency $\Delta$ \\
\midrule
City A & 1,872 & 142.0 & 06:52:48 & 115.37 & $+3.38\%$ \\
City B & 1,916 & 130.1 & 11:33:42 & 109.12 & $+0.68\%$ \\
City C & 1,880 & 117.4 & 05:50:59 & 103.32 & $+4.98\%$ \\
City D & 1,952 & 132.6 & 11:36:50 & 112.43 & $+3.33\%$ \\
\bottomrule
\end{tabular}
\renewcommand{\arraystretch}{1}
\end{table}

\subsection{Production A/B Tests}
\label{sec:production-ab}

We use DispatchEvolve to evolve the incumbent dispatch engines in Cities A, B,
E, and F and deploy the resulting engines in online A/B tests. The retained
analysis windows contain 14, 14, 12, and 7 valid days, respectively.
Table~\ref{tab:production-ab} reports the experimental results.
As shown in the table, the engines evolved by DispatchEvolve achieve
nominally significant improvements in both CR and GMV in Cities A and E. City A further
improves the driver experience with a nominally significant reduction in DCAA ($-3.09\%$). In City A, ETA increases by $0.82\%$ ($p=0.0003$), while PCAA shows no statistically significant change ($-0.80\%$, $p=0.6153$), reflecting a practical latency--fulfillment trade-off under expanded matching.
In each city, the deployed engine is selected from the final offline-feasible Pareto archive via pairwise ranking with the frozen online-uplift assessment (Section~\ref{sec:preference-tuning}).

\section{Related Work}
\label{sec:related}

\textbf{LLM-driven program evolution and automated heuristic design.}
A growing line of work places a language model in a loop with an evaluator to
discover programs and heuristics. Building on the code-generation ability of
large models~\cite{chen2021codex,li2022alphacode}, FunSearch~\cite{funsearch}
evolves programs against a scored objective, AlphaEvolve~\cite{alphaevolve}
extends the paradigm to system-level code artifacts under multiple metrics,
and OPRO~\cite{opro} casts the model itself as an optimizer. Related methods
automate heuristic design: EoH~\cite{eoh} co-evolves ideas and code,
ReEvo~\cite{reevo} adds reflective evolution, MCTS-AHD~\cite{mctsahd}
organizes search with Monte Carlo Tree Search, and MEoH~\cite{meoh} retains
multi-objective trade-offs. OpenEvolve~\cite{openevolve} and
ShinkaEvolve~\cite{shinkaevolve} provide reusable implementations of this
paradigm, while recent frameworks extend evolutionary and self-evolving LLM
agents to automated data-science workflows~\cite{liu2026dsflow,yang2026evods}.
Multi-objective search often uses Pareto dominance to compare solutions
and hypervolume to evaluate sets of solutions~\cite{miettinen1999moo,deb2002nsga2,zitzler1999spea}.
Most program evolution methods assume a predefined task, a reliable
offline score, and the freedom to rewrite and re-evaluate the program.
DispatchEvolve treats the program optimizer as an
interchangeable component and supplies what a production engine lacks:
trace-grounded discovery of what to optimize, guarded local evaluation, and
Pareto-guided integration of complete engines.

\textbf{Learning-based dispatching in ride-hailing marketplaces.}
Order dispatching has mostly been formulated as learning or planning within a
fixed model class. Early production systems use combinatorial
assignment~\cite{zhang2017taxi}; Xu et al.~\cite{xu2018dispatch} combine
learning with large-scale combinatorial planning, and Tang et
al.~\cite{tang2019dispatch} learn a deep value network for multi-driver
assignment. Multi-agent reinforcement learning further addresses mean-field
coordination~\cite{li2019meanfield}, order--vehicle distribution
matching~\cite{zhou2019marl}, joint dispatch and fleet
management~\cite{jin2019coride}, and driver
repositioning~\cite{lin2018fleet}, as surveyed by Qin et
al.~\cite{qin2022rlreview}. More broadly, LLM-based urban agents~\cite{han2025urbanagents}
have been applied to ride-hailing assistants~\cite{ning2025dima}, joint dispatching
and repositioning~\cite{lyu2026llm}, and agentic user profiling for industrial
dispatch~\cite{lyu2026profillm}.
These methods improve a preselected component and assume that both the
intervention target and model form are given. DispatchEvolve instead discovers
which spatiotemporal scenarios and policy code to change under coupled
non-regression constraints. Offline evaluation can estimate potential
uplift from historical data~\cite{gilotte2018offline}, while controlled
A/B tests measure the effects of deploying a change in
production~\cite{kohavi2020trustworthy}. DispatchEvolve uses offline replay
to check feasibility and determine Pareto dominance. We use historical
A/B outcomes only to train the model that ranks feasible, non-dominated
engines for deployment.

\section{Conclusion}
\label{sec:conclusion}

We present DispatchEvolve, a framework for constrained multi-objective evolution of production ride-hailing dispatch engines. Trace-Grounded Local Policy Evolution discovers scenario-specific opportunities from traces and evolves only implicated policies under local guardrails, while Pareto-Guided Global Engine Integration assembles complete engines, retains feasible non-dominated ones in a cross-round archive, and ranks them using historical A/B records. On held-out logs from four cities, DispatchEvolve is the only evaluated method to improve all six objectives in every city under the matched budget, achieving a macro-average feasible improvement of $0.350\%$ versus $0.088\%$ for the strongest baseline. Production A/B tests further yield positive CR and GMV point estimates in every city, with nominally significant gains in Cities~A and~E. DispatchEvolve thus accelerates discovering globally feasible engines within the editable scope, complemented by city-level monitoring. In future work, we plan to co-evolve the pipeline structure alongside policy code and incorporate continual online feedback for faster adaptation across non-stationary markets.

\begin{acks}
This work was supported by the National Natural Science Foundation of China (Grant No. 62572417) and the Guangdong Provincial Key Laboratory of Frontier Basic Science for All-domain Intelligence (Grant No. 2026B1212010006).
\end{acks}

\newpage
\bibliographystyle{ACM-Reference-Format}
\bibliography{sample-base}

\appendix

\section{The DispatchEvolve Algorithm}
\label{app:algo}

Table~\ref{tab:notation} collects the core notation used throughout Sections~\ref{sec:problem} and~\ref{sec:method}; auxiliary symbols are defined inline at first use. Algorithm~\ref{alg:dispatchevolve} condenses the full two-stage round loop of Section~\ref{sec:method} into pseudocode; the one-time preference tuning in Section~\ref{sec:preference-tuning} precedes this procedure, which assumes both decision modules are frozen.

\begin{table}[hb]
\centering
\caption{Core notation used throughout Sections~\ref{sec:problem} and~\ref{sec:method}. Auxiliary symbols are defined inline at first use.}
\label{tab:notation}
\small
\renewcommand{\arraystretch}{0.88}
\begin{tabular}{@{}l p{0.71\columnwidth}@{}}
\toprule
Symbol & Meaning \\
\midrule
$E_0$ & initial engine; reference for global feasibility \\
$E_r$, $E^{\star}$ & round-$r$ incumbent; final selected output engine \\
$E{=}(P,L)$, $\mathcal{E}$ & engine (pipeline, policy set); search space, Eq.~\eqref{eq:engine} \\
$D_{\mathrm{evo}}$, $D_{\mathrm{test}}$ & evolution and frozen test replay sets (Section~\ref{sec:problem}) \\
$D_s$ & scenario-$s$ subset of $D_{\mathrm{evo}}$ \\
$H$, $R$ & historical A/B records used for preference tuning; maximum number of rounds \\
$\widehat{\mathbf{m}}$, $\Delta\widehat{\mathbf{m}}$ & direction-unified metric vector; change relative to the reference engine \\
$\mathcal{M}$, $j$, $\rho$ & objective set; primary objective index; local tolerance \\
$o{=}(s,j,L_o)$, $\mathcal{O}_r$ & opportunity (scenario, objective, policies); set of all accepted opportunities in round $r$ \\
$c_i$, $\mathcal{C}_r$ & local policy candidate; round candidate set \\
$M_r$ & scenario memory (carried across rounds) \\
$\mathbf{z}$, $\Gamma$, $E_{\mathbf{z}}$ & candidate combination vector; integration operator; assembled engine \\
$G_r$, $\mathcal{Z}_r$ & candidate relation graph; relation-feasible space \\
$\mathcal{A}^{\mathrm{P}}$ & cross-round Pareto archive initialized with $E_0$ \\
$\mathbf{r}_{\mathrm{HV}}$, $\mathcal{R}$ & hypervolume reference point; Pareto reference set \\
\bottomrule
\end{tabular}
\renewcommand{\arraystretch}{1}
\end{table}

\begin{algorithm}[t]
\caption{DispatchEvolve}
\label{alg:dispatchevolve}
\footnotesize
\begin{algorithmic}[1]
\REQUIRE initial engine $E_0$; evolution set $D_{\mathrm{evo}}$ ($D_{\mathrm{test}}$ never read); objectives $\mathcal{M}$; unified tolerance $\rho$; frozen preference-tuned decision modules; reference limit; per-stage budgets; max rounds $R$
\ENSURE selected engine $E^{\star}$
\STATE $E_1,E^{\star}\gets E_0,E_0$; $\mathcal{A}^{\mathrm{P}}\gets\{E_0\}$ with $\mathbf{r}_{\mathrm{HV}}=-\rho\mathbf{1}$; $\mathrm{feedback},M_1\gets\varnothing,\varnothing$
\FOR{$r\gets 1,\dots,R$}
  \STATE run $E_r$ on $D_{\mathrm{evo}}$ to obtain decision traces and current performance
  \STATE \emph{$\triangleright$ Stage I: Trace-Grounded Local Policy Evolution}
  \STATE $\widetilde{\mathcal{O}}_r\gets$ propose scenarios, summaries, and opportunities $o{=}(s,j,L_o)$ from traces and $M_r$
  \STATE $\mathcal{O}_r,\widetilde{M}_r\gets\textsc{OpportunityCritic}(\widetilde{\mathcal{O}}_r,M_r)$
  \STATE $\mathcal{C}_r\gets\varnothing$
  \FORALL{$o$ selected from $\mathcal{O}_r$ within per-round opportunity budget}
    \STATE $\mathcal{C}_o,\widetilde{M}_r\gets\textsc{LocalPolicyEvolution}(E_r,o,D_s,\widetilde{M}_r)$ \COMMENT{successes only}
    \STATE $\mathcal{C}_r\gets\mathcal{C}_r\cup\mathcal{C}_o$
  \ENDFOR
  \STATE $M_{r+1}\gets\widetilde{M}_r$
  \IF{$\mathcal{C}_r=\varnothing$}
    \STATE $E^{\star}\gets E_r$; \textbf{break}
  \ENDIF
  \STATE \emph{$\triangleright$ Stage II: Pareto-Guided Global Engine Integration}
  \STATE $G_r\gets$ relation graph over $\mathcal{C}_r$
  \WHILE{combination budget remains}
    \STATE $\mathcal{R}\gets$ reference combinations from $\mathcal{A}^{\mathrm{P}}$ (target-extremal $+$ hypervolume)
    \STATE $\mathbf{z}\gets$ LLM proposal from $\mathcal{R},G_r,\mathrm{feedback}$; \; $E_{\mathbf{z}}\gets\Gamma(E_r,\mathcal{C}_r,\mathbf{z})$
    \IF{$E_{\mathbf{z}}$ not runnable or violates $G_r$}
      \STATE \textbf{continue}
    \ENDIF
    \STATE $\Delta\widehat{\mathbf{m}}(E_{\mathbf{z}},E_0;D_{\mathrm{evo}})\gets$ full-data evaluation; append to $\mathrm{feedback}$
    \IF{$\forall j,\Delta\widehat{m}_j\!\ge\!0$, $\exists j,\Delta\widehat{m}_j\!>\!0$, and operational constraints pass}
      \STATE $\mathcal{A}^{\mathrm{P}}\gets\mathrm{nd}\bigl(\mathcal{A}^{\mathrm{P}}\cup\{E_{\mathbf{z}}\}\bigr)$
    \ENDIF
  \ENDWHILE
  \STATE $E_{r+1}\gets\operatorname{Top}\!\left(\operatorname{Rank}_{\theta_{\mathrm{up}}}\bigl(\mathrm{nd}(\mathcal{A}^{\mathrm{P}})\bigr)\right)$; \; $E^{\star}\gets E_{r+1}$
  \IF{$\mathcal{A}^{\mathrm{P}}$ gained no new engine this round}
    \STATE \textbf{break}
  \ENDIF
\ENDFOR
\RETURN $E^{\star}$
\end{algorithmic}
\end{algorithm}

\section{Additional Results and~Implementation~Details}
\label{app:additional-results}

\subsection{Policy-Trace Case Study}
\label{app:policy-trace-case-study}

To make the end-to-end mechanism concrete, we follow one admitted opportunity from discovery to global integration. DispatchEvolve identifies a scenario in which orders wait substantially longer despite ample nearby driver supply and selects AR as the primary objective. Joining this outcome gap with the execution trace localizes the candidate loss to an ETA filter: under the original engine $E_0$, this stage removes 246 of the 968 source order--driver pairs, and 33 orders are left without an eligible driver. This evidence suggests that the ETA boundary is overly restrictive for this scenario, rather than calling for an indiscriminate expansion of the candidate pool.

\begin{figure}[t]
\centering
\includegraphics[width=0.944\columnwidth]{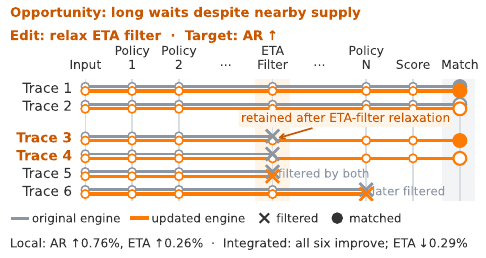}
\Description{Policy-trace case study with six illustrative traces under the original and updated engines. Relaxing the ETA filter allows two illustrated traces to reach later anonymized policies, scoring, and matching.}
\caption{Policy-trace case study of local editing and full-engine integration.}
\label{fig:policy-trace}
\end{figure}

Local evolution conditionally relaxes only this ETA filter while preserving the remaining policy sequence and matching solver. We replay the original and updated engines on the same frozen scenario with identical inputs. Figure~\ref{fig:policy-trace} summarizes the execution change using six illustrative traces. The gray and orange paths follow the same anonymized policy chain until the ETA filter. Traces 3 and 4 show candidates retained for later policies and scoring: Trace 3 reaches matching, while Trace 4 remains unmatched. Trace 5 is filtered by both engines, and Trace 6 is removed by a later policy. Thus, the edit changes which candidates reach scoring and matching without modifying the solver.

\begin{table*}[t]
\centering
\caption{Abstracted prompt templates used by DispatchEvolve. Braced terms denote runtime-injected evidence.}
\label{tab:app-prompt-templates}
\footnotesize
\renewcommand{\arraystretch}{0.95}
\begin{tabular*}{\textwidth}{@{\extracolsep{\fill}}p{0.19\textwidth}p{0.77\textwidth}@{}}
\toprule
Module & Key prompt structure \\
\midrule
Opportunity construction &
\textbf{Role:} production dispatch analyst.
\textbf{Task:} identify an actionable scenario and form $o=(s,j,L_o)$.
\textbf{Inputs:} \{\texttt{TRACE\_SUMMARY}\}, \{\texttt{METRIC\_GAPS}\}, \{\texttt{POLICY\_ACTIVITY}\}, and \{\texttt{SCENARIO\_MEMORY}\}.
\textbf{Guidelines:} use observable conditions, retain material coverage, distinguish exogenous weakness from an editable policy gap, and name one primary objective.
\textbf{Output:} scenario rule, objective, related policy set, and~\mbox{concise evidence}. \\
\addlinespace[1.5pt]
Opportunity critic &
\textbf{Role:} conservative semantic gate.
\textbf{Task:} decide whether the proposed opportunity should enter local evolution.
\textbf{Inputs:} \{\texttt{OPPORTUNITY}\}, scenario distribution, performance gap, policy evidence, and prior outcomes.
\textbf{Checks:} actionability, attribution to $L_o$, evidence sufficiency, and guardrail risk.
\textbf{Output:} \texttt{ACCEPT} or \texttt{REJECT} with a short evidence-grounded reason. \\
\addlinespace[1.5pt]
Local policy evolution &
\textbf{Role:} bounded dispatch-policy programmer.
\textbf{Task:} improve primary objective $j$ on $D_s$.
\textbf{Inputs:} editable policy source \{\texttt{POLICIES}\}, scenario definition, replay metrics, previous candidate, and evaluator feedback.
\textbf{Constraints:} edit only $L_o$, preserve interfaces and runnability, and respect all local metric guardrails.
\textbf{Output:} a complete candidate implementation plus a concise change summary. \\
\addlinespace[1.5pt]
Relation and composition &
\textbf{Role:} full-engine integrator.
\textbf{Task:} identify candidate interactions and propose a globally promising combination.
\textbf{Inputs:} \{\texttt{LOCAL\_CANDIDATES}\}, modified policies, local effects, relation graph $G_r$, Pareto references $\mathcal{R}$, and prior full-replay feedback.
\textbf{Constraints:} exclude hard conflicts, respect required ordering, and never infer global metrics by summing local gains.
\textbf{Output:} candidate subset, integration order, and short rationale for full-engine evaluation. \\
\addlinespace[1.5pt]
Online-uplift assessment &
\textbf{Role:} pre-deployment experiment reviewer.
\textbf{Task:} choose which of two offline-feasible, non-dominated engines is likely to perform better online.
\textbf{Inputs:} the shared market context and each engine's policy design and offline metric changes.
\textbf{Constraints:} use only pre-deployment evidence. Keep offline feasibility and Pareto dominance fixed.
\textbf{Output:} the preferred engine (\texttt{A} or \texttt{B}). \\
\bottomrule
\end{tabular*}
\renewcommand{\arraystretch}{1}
\end{table*}

Paired replay validates the intervention while exposing its local trade-off. ETA-filter removals fall from 246 to 237, finally eligible pairs rise from 719 to 728, and orders without an eligible driver fall from 33 to 31. The number of matched pairs remains 151, while the retained candidate set changes. Relative to $E_0$, AR increases by $0.756\%$, CR by $0.570\%$, and DCAA improves by $1.090\%$; mean ETA, however, regresses by $0.255\%$. The candidate is useful for its target scenario but is not by itself a globally balanced engine.

DispatchEvolve subsequently composes this candidate with 15 others: eight target AR, three PCAA, two DCAA, and two CR. Full-engine replay of the resulting 16-candidate composition improves all six objectives relative to $E_0$: CR by $0.325\%$, AR by $0.751\%$, GMV by $0.138\%$, ETA by $0.285\%$, PCAA by $0.148\%$, and DCAA by $0.526\%$ (direction-aligned). Its global ETA gain shows that integration can absorb the local ETA cost while preserving the AR gain.

\subsection{Baselines}
\label{app:baseline-mechanisms}

We compare against six LLM-based program-evolution baselines:
\begin{itemize}
  \item \textbf{RandomSample:} independently samples candidate programs from $E_0$ without reusing prior feedback~\cite{llm4ad}.
  \item \textbf{HillClimb:} maintains one incumbent and accepts a refinement only when it improves the objective~\cite{llm4ad}.
  \item \textbf{MEoH:} uses dominance and dissimilarity selection to retain candidates that are non-dominated in objective space and diverse in code space~\cite{meoh}.
  \item \textbf{MCTS-AHD:} organizes generated heuristics in a Monte Carlo search tree with UCB selection, LLM expansion, and reward back-propagation~\cite{mctsahd}.
  \item \textbf{OpenEvolve:} combines island populations with a MAP-Elites-style archive and periodic cross-island migration~\cite{openevolve}.
  \newpage
  \item \textbf{ShinkaEvolve:} uses weighted parent selection, archive inspirations, and multi-island lineages to balance refinement and exploration~\cite{shinkaevolve}.
\end{itemize}

\subsection{Preference-Tuning Objective}
\label{app:dpo-objective}

For either decision module in Section~\ref{sec:preference-tuning}, let $x$ be its evidence-conditioned prompt and let $y^+$ and $y^-$ be the preferred and dispreferred responses. Starting from reference model $\pi_{\mathrm{ref}}$, define
\begin{equation}
r_\theta(x,y)=\log\frac{\pi_\theta(y\mid x)}{\pi_{\mathrm{ref}}(y\mid x)}.
\end{equation}
Direct Preference Optimization minimizes
\begin{equation}
\label{eq:dpo}
\mathcal{L}_{\mathrm{DPO}}(\theta)
=-\mathbb{E}_{(x,y^+,y^-)}
\log\sigma\!\left(\beta\left[r_\theta(x,y^+)-r_\theta(x,y^-)\right]\right),
\end{equation}
where $\beta$ controls deviation from $\pi_{\mathrm{ref}}$.

\subsection{Prompt Templates and Design Rationale}
\label{app:prompt-templates}

Table~\ref{tab:app-prompt-templates} outlines the five LLM prompts. The project page (\url{https://dispatchevolve.github.io/}) provides runnable code, configurations, and a synthetic demo.

Stage~I asks whether a scenario admits a safe, attributable local gain. Stage~II asks whether surviving local gains compose into a globally feasible engine. In Stage~I, issuing a binary \texttt{ACCEPT}/\texttt{REJECT} critic verdict avoids relying on hand-tuned thresholds over uncalibrated scores, and restricting edits to $L_o$ under the shared tolerance $\rho$ keeps each scenario-level gain attributable to a small policy set. In Stage~II, because local gains are non-additive across overlapping traffic and shared policies, the relation graph prunes incompatible pairs up front and every assembled engine is re-evaluated on $D_{\mathrm{evo}}$ against $E_0$. Historical A/B outcomes provide preference labels during training. At inference, the frozen assessment compares pairs of feasible, non-dominated engines using only pre-deployment evidence. We rank engines by their win counts~\eqref{eq:uplift-rank}.

\end{document}